\documentclass{article}

\usepackage{arxiv}

\usepackage[utf8]{inputenc} 
\usepackage[T1]{fontenc}    
\usepackage{hyperref}       
\usepackage{url}            
\usepackage{booktabs}       
\usepackage{amsfonts}       
\usepackage{nicefrac}       
\usepackage{microtype}      

\usepackage{lipsum}         
\usepackage{graphicx}
\usepackage[numbers,sort&compress]{natbib}
\usepackage{doi}
\usepackage{amsthm}
\usepackage{amsmath}
\usepackage{amssymb}
\usepackage{amsfonts}
\usepackage{amsthm}

\newtheorem{proposition}{Proposition}

\usepackage{hyperref}
\usepackage{cleveref}

\title{ReCASE: Cross-Embodiment Evaluation of Robot Execution Quality}

\author{%
	\textbf{Weiling Chen \quad Siyu Liao \quad Yinhua Wu} \\[0.5em]
	\textbf{Liuxiang Qiu \quad Tiesong Zhao}
}

\renewcommand{\shorttitle}{\textit{ReCASE: Cross-Embodiment Evaluation of Robot Execution Quality}}

\hypersetup{
	pdftitle={ReCASE: Cross-Embodiment Evaluation of Robot Execution Quality},
	pdfsubject={Robotics, Action Quality Assessment, Cross-Embodiment},
	pdfauthor={Weiling Chen, Siyu Liao, Yinhua Wu, Liuxiang Qiu, Tiesong Zhao},
	pdfkeywords={Action Quality Assessment, Cross-Embodiment, Robot Execution Quality, Video Evaluation},
}

\begin{document}
\maketitle

\begin{abstract}
	Execution quality in robot manipulation is still judged against task-specific rubrics, so the resulting scores are neither comparable across platforms nor reusable on new tasks. In this paper, we show that a single reference behavior video can instead anchor one common quality scale across embodiments. The reference can be a human demonstration or a well-executed robot rollout. Quality is then the similarity between a robot execution and this reference. At deployment, applying this evaluator to a new task needs no per-task criteria or judge tuning and no platform-specific instrumentation. We propose the Reference-anchored Cross-embodiment Action Similarity Evaluator (ReCASE). ReCASE computes this similarity to be insensitive to viewpoint and appearance, to unsynchronized timing, and to kinematic differences. ReCASE instantiates these insensitivities with interaction-centric hand-object features, differentiable stage-level alignment, and a language-conditioned shared human-robot space, and then aggregates multiple views into one score. On a curated RH20T subset covering 104 tasks and three robot configurations, ReCASE reaches PLCC 0.6890 and SRCC 0.7092 against operator ratings, with a mean absolute error of 1.9260 on the 0 to 9 scale. Under brightness, noise, JPEG, and speed perturbations, mean absolute score changes stay below 0.37 points on the 0 to 9 scale. Code will be released after the peer review process.
\end{abstract}


\section{Introduction}
\label{sec:intro}

Vision-Language-Action (VLA) models are rapidly approaching real-world deployment. Pretrained on large-scale robot demonstrations, models such as OpenVLA~\cite{kim2024openvla} generalize across tasks and embodiments. As robots move from laboratories into daily applications, how well a robot executes a task becomes as important as whether it
succeeds. Execution quality underlies trust in deployed systems, diagnosis of imperfect behaviors, and continual improvement of policies. This raises a natural question. How is execution quality currently measured?

\begin{figure}[t]
	\centering
	\includegraphics[width=\columnwidth, height=5.2cm]{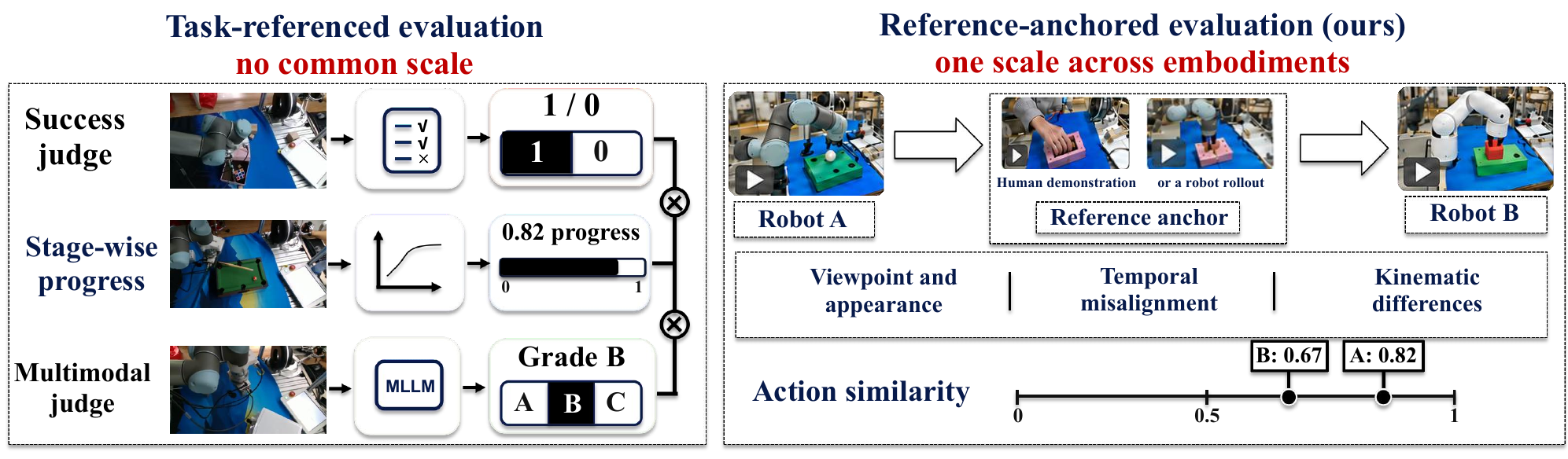}
	\caption{\textbf{Task-referenced versus reference-anchored evaluation.}
		\textbf{Left:} Existing evaluators rely on task-specific criteria 
		to assess success, execution progress, or overall performance, 
		without a common evaluation scale.
		\textbf{Right:} Our approach uses a human demonstration or a 
		well-executed robot rollout as a reference anchor and quantifies 
		execution quality through cross-embodiment action similarity. 
		This provides a common evaluation scale across embodiments while 
		requiring the model to account for differences in viewpoint and 
		appearance, temporal misalignment, and kinematics.}
	\label{fig:paradigm}
\end{figure}

As shown in Fig.~\ref{fig:paradigm} (left), existing evaluators are mostly task-referenced, in that they define quality through criteria specified for each task. Three families dominate, namely success judges, stage-wise evaluators, and multimodal judges. Success judges watch a
recorded rollout and decide whether the task was completed. RoboJev fine-tunes a vision-language model into such a
judge~\cite{chen2026robojev}, while VISOR prompts commercial
vision-language models as test oracles that issue pass/fail
verdicts~\cite{saurabh2026visor}. Stage-wise evaluators define, for every task, a sequence of progress checks and score how far an execution proceeds. RoboEval instruments tasks with metrics that trace stagewise progress and locate failure modes~\cite{wang2025roboeval}, and Robo2Process builds a benchmark of process-aware questions that tests
whether a model understands how manipulation unfolds~\cite{xia2026robo2process}. Multimodal judges use large multimodal models directly as judges of each rollout. MLLM-as-a-Judge studies this judging paradigm in general
domains~\cite{chen2024mllmasajudge}, and Eval-Actions instantiates it with a trained evaluator for robot execution quality~\cite{liu2026evalactions}. Each family thus couples evaluation to task-specific engineering, and the coupling must be rebuilt on every new task or platform.

In all of these designs, quality is defined relative to the task itself, and humans enter only as sources of supervision. In robot learning, by contrast, humans are already the standard, since robots acquire manipulation skills by imitating human demonstrations~\cite{li2025imitation}. We adopt this standard in evaluation and define quality as resemblance to a reference behavior rather than conformance to task criteria. A reference behavior can be recorded only as a video, since robot-specific signals such as kinematic states are not obtainable from human demonstrations, and video is the one modality humans and robots share. Execution quality is therefore the similarity between a robot execution video and this reference video, typically a human demonstration (Figure~\ref{fig:paradigm}, right). This defines cross-embodiment action similarity, the paradigm we study. Defining
quality this way needs no platform-specific criterion, so scores are defined across embodiments and rest on one common scale. Deployment then requires only a recorded reference behavior for each new task, with no new criteria or judge tuning and no platform-specific instrumentation. Realizing this paradigm raises three challenges, which we analyze next.

First, the reference and the execution are recorded from different viewpoints and under different appearance conditions, so their raw visual evidence is not directly comparable. Second, the two videos progress at unrelated paces, so the same timestamp can pair frames from different action stages. Third, human hands and robot grippers follow different kinematics, so their
motions are not expressed in a common space. These three challenges jointly determine the design of any evaluator under this paradigm. To this end, we present the Reference-anchored Cross-embodiment Action Similarity Evaluator (ReCASE), a framework designed to resolve all three. ReCASE extracts interaction-centric features that survive viewpoint and appearance change, aligns action stages in time without assuming synchronization, maps both videos into one shared semantic space where similarity is well defined, and fuses evidence from multiple camera views into a single quality score.

Our contributions are summarized as follows.
\begin{itemize}
	\item We reformulate robot execution quality as cross-embodiment similarity to one reference behavior video, replacing per-task rubrics with a single common scale, and analyze three challenges raised by this paradigm, namely viewpoint and appearance gaps, unsynchronized timing, and kinematic differences, and prove that a valid scoring function must factor through reparametrization orbits of the two videos.
	\item We address the three challenges in ReCASE with interaction-centric hand-object features, differentiable stage-level alignment, and a language-conditioned shared human-robot space, and fuse evidence from multiple camera views into one score.
	\item We validate the paradigm with an evaluation built around its claims, namely agreement with operator ratings on par with existing evaluators at a fraction of their deployment machinery, component-wise ablations confirming that the components answering the three challenges contribute measurably, with semantic consistency the largest contributor rather than a stack of borrowed modules, and bounded score changes under visual and temporal perturbations across diverse manipulation tasks and robot configurations.
\end{itemize}

\section{Related Work}
\label{sec:related}

We review evaluation methods in robot learning and the datasets that
support them.

\noindent\textbf{Success judges.}
Success judges read recorded rollouts and issue a verdict on task
completion.
RoboJev fine-tunes an open-weight vision-language model as an
episode-level judge~\cite{chen2026robojev}, while VISOR prompts
commercial vision-language models as test oracles, whose self-reported uncertainty turns out to be a weak signal of correctness~\cite{saurabh2026visor}.
Beyond binary verdicts, AHA trains an open vision-language model to
detect failures and explain them in language~\cite{duan2025aha}, and
FailBench evaluates thirteen such judges on 2,197 manipulation
attempts from fourteen public sources, where the best detector reaches
only 0.77 mean balanced accuracy~\cite{navasardyan2026failbench}.
A common trait of this line is that correctness is defined against the
task itself, and each new domain needs a judge tuned or prompted for
it.

\noindent\textbf{Stage-wise evaluators.}
Stage-wise evaluators measure progress against checkpoints specified
for each task.
RoboEval instruments manipulation tasks with standardized metrics that
trace stagewise progress and localize failure
modes~\cite{wang2025roboeval}, and Robo2Process probes process
understanding with questions about how manipulation
unfolds~\cite{xia2026robo2process}.
A related strategy references object kinematics instead.
The Constraint-Referenced Strategy (CRS) projects the commanded
end-effector twist onto the joint axis of an articulated object, which
separates progress along the joint from off-constraint waste, but it
requires a joint model and a scripted controller for each
object~\cite{bonin2026constraint}.
Precision in this line therefore comes at the cost of per-task
instrumentation.

\noindent\textbf{Multimodal judges and reward models.}
Multimodal judges and reward models score behavior directly.
MLLM-as-a-Judge benchmarks multimodal large language models as judges
across general vision-language tasks~\cite{chen2024mllmasajudge}, and
Eval-Actions trains an evaluator that predicts quality scores from RGB
temporal evidence and compact kinematic
summaries~\cite{liu2026evalactions}.
Behavior critics use video-language models to catch undesirable robot
behaviors that task success cannot reveal~\cite{guan2024task}.
Reward models learn dense scores from supervision at scale, either
hierarchical visual-instruction correlation rewards from action-free
videos~\cite{hung2025victor}, or general-purpose reward models trained
on one million trajectories from twenty-one embodiments with
trajectory-level preference
supervision~\cite{liang2026robometer}.
What these methods share is a scoring standard learned from
human-provided supervision. Closest to our setting, Dietzel and Martin [4] benchmark similarity measures for human-robot motion correspondence. We instead turn such similarity into a scalar quality score anchored on one reference video.
ReCASE relocates the standard into the data, where one reference video
per task carries the scoring criterion, so applying the evaluator to a new task needs no new criteria or judge tuning and no platform-specific instrumentation.

\noindent\textbf{Robot manipulation datasets.}
Robot manipulation datasets mainly serve policy learning, and their
evaluation protocols reduce to success rates.
RH20T is a large-scale robot manipulation dataset with more than
110,000 real-world sequences across multiple robot platforms.
Each robot sequence is recorded together with a human demonstration
video, a language description, and an operator rating from 0 to
9~\cite{fang2024rh20t}.
Quality ratings of this kind are rare in manipulation datasets, and
the multi-platform coverage of RH20T matches the cross-embodiment
setting studied in this work.

\section{Methodology}
\label{sec:method}

\begin{figure*}[t]
	\centering
	\includegraphics[width=\textwidth]{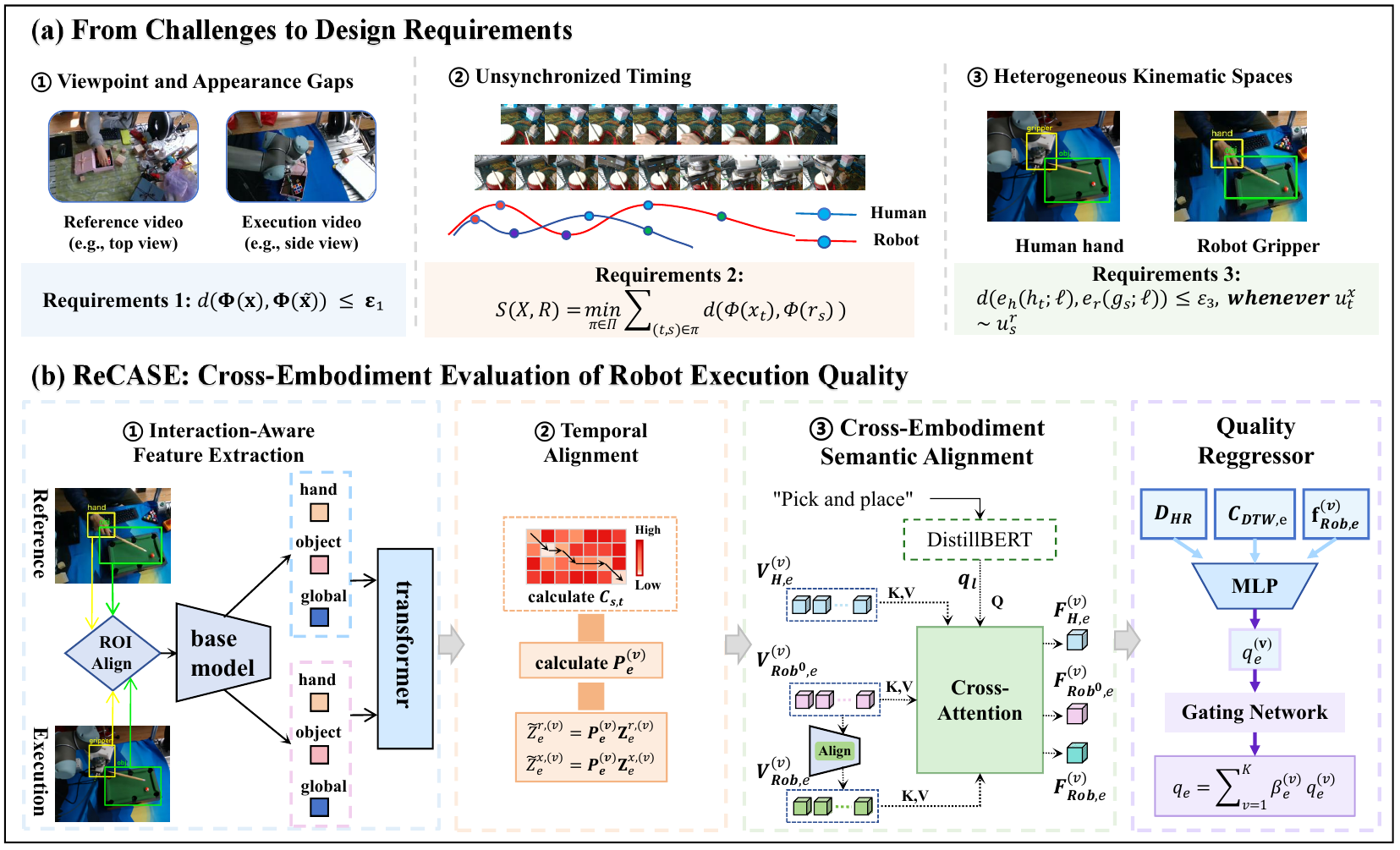}
	\caption{\textbf{Overview of the ReCASE framework.} (a) The three challenges and the design requirements they impose. (b) The scoring pipeline, in which modules 1 to 3 answer Challenges 1 to 3 and module 4 fuses view-level scores into one episode-level score.}
	\label{fig:framework}
\end{figure*}

\subsection{Reference-anchored evaluation}
\label{sec:refan}

Under the paradigm defined above, we formalize execution quality as the similarity between the robot execution video and a reference video. Given an execution video $X = \{x_t\}_{t=1}^{T_x}$ and a reference video $R = \{r_s\}_{s=1}^{T_r}$ with frames $x_t, r_s \in
\mathbb{R}^{H \times W \times 3}$ and lengths $T_x, T_r \in \mathbb{N}$,
a language task description $\ell$, the evaluator $f_\Theta(X, R,
\ell) = q$, parametrized by $\Theta$, outputs a score $q \in [0,9]$ on the operator rating scale of RH20T~\cite{fang2024rh20t}. Since the rating criteria of RH20T are not published, we state three challenges as design requirements on the scoring function and verify them experimentally in Section~\ref{sec:experiments}. 

\subsection{Three challenges and the structure of valid evaluators}
\label{sec:3.2}

\noindent\textbf{Challenge 1. Viewpoint and appearance invariance.}
A frame $x$ is generated from the interaction state $u$ under a camera pose $c \in SE(3)$ and appearance factors $a$, written as $x = \gamma(u; c, a)$. The extractor $\Phi$ must depend only on the interaction content,
\begin{equation}
	d\big(\Phi(x), \Phi(\tilde{x})\big) \le \varepsilon_1,
	\label{eq:c1}
\end{equation}
where $x$ and $\tilde{x}$ observe the same $u$ under different viewpoints and appearance, $d$ is a distance in feature space, and $\varepsilon_1 \ge 0$ is a tolerance.

\noindent\textbf{Challenge 2. Stage-correspondent similarity.}
The two videos progress at unrelated paces, so matching the $t$-th frame of one video against the $t$-th frame of the other pairs content from different stages and produces spurious errors. The score must be decided by corresponding
stages rather than frame indices. Let $\Pi$ be the set of monotone paths from $(1, 1)$ to $(T_x, T_r)$, and define
\begin{equation}
	S(X, R) = \min_{\pi \in \Pi} \sum_{(t,s) \in \pi}
	d\big(\Phi(x_t), \Phi(r_s)\big),
	\label{eq:c2}
\end{equation}
where $\pi$ is a warping path that pairs frames of the two videos. Monotonicity preserves the causal order of stages, and the minimum selects the least costly legal correspondence rather than recovering the true alignment, so discriminative power comes from feature training and end-to-end optimization.

\noindent\textbf{Challenge 3. Cross-embodiment alignment.}
A human arm and a robot gripper differ in morphology and kinematics. We require a shared feature space, conditioned on $\ell$, in which features of the same semantic stage lie close,
\begin{equation}
	d\big(e_h(h_t; \ell), e_r(g_s; \ell)\big) \le \varepsilon_3,
	\quad \text{whenever } u^x_t \sim u^r_s,
	\label{eq:c3}
\end{equation}
where $e_h$ and $e_r$ are feature encoders of the human side and the robot side, each mapping an observation conditioned on $\ell$ into the shared space $\mathbb{R}^{D}$, $h_t$ and $g_s$ are observations of the two sides, $u^x_t$ and $u^r_s$ are the interaction states at the two frames, $\sim$ denotes stage-level semantic correspondence defined by language, and $\varepsilon_3 \ge 0$ is a tolerance.

Together, the scoring function is constant along three nuisance dimensions, namely the observation condition, the time index, and the embodiment form, and varies only with the action content. We make this requirement precise. Let $\mathcal{G}_t$ be the group of strictly increasing endpoint-fixing reparametrizations of the time axis, acting on sequences by $(\varphi \cdot X)_{\varphi(t)} = x_t$, where sequences are read as piecewise-constant signals on continuous time. Let $\kappa_{\ell}$ denote the task-conditional kinematic correspondence between human and robot executions.

\begin{proposition}[Structure imposed by the three challenges]
	\label{prop:factor}
	Let $f$ be a scoring function. (i) If $f$ is invariant to a reparametrization of either video argument,
	$f(X, \varphi \cdot R, \ell) = f(X, R, \ell)$ and symmetrically $f(\varphi \cdot X, R, \ell) = f(X, R, \ell)$ for all $\varphi \in \mathcal{G}_t$, then $f$ factors through the reparametrization orbit, $f(X, R, \ell) = \bar{f}([X], [R], \ell)$, where $[X]$ is the
	orbit of $X$ under $\mathcal{G}_t$.
	(ii) The stage-correspondent similarity $S(X, R) = \min_{\pi \in \Pi}
	\sum_{(t,s) \in \pi} d(\Phi(x_t), \Phi(r_s))$ is invariant to a reparametrization of either argument.
\end{proposition}
\emph{Proof sketch.} (i) By assumption $f$ is constant on each orbit, hence it descends to the orbit space, which gives the claimed factorization. (ii) For $\varphi \in \mathcal{G}_t$, the map $\pi \mapsto (\mathrm{id} \times \varphi)(\pi)$ is a bijection from
$\Pi$ onto itself, and the matched pairs $(t, s)$ and
$(t, \varphi(s))$ contain the same content and therefore incur the same cost, so the minimum is unchanged. The same argument holds for the soft-minimization used in our implementation, since it is a symmetric function of the path costs. \qed

Proposition~\ref{prop:factor} reduces the design of a valid evaluator to the construction of a representation $\Psi$ that discards observation nuisance, is constant along reparametrization orbits, and commutes with the kinematic correspondence in the sense that $\Psi(\kappa_{\ell}(h)) = A_{\ell} \Psi(h)$ for a fixed alignment $A_{\ell}$. The three modules of Sections~\ref{sec:3.4} to ~\ref{sec:3.6} instantiate these three properties, and the gating network fuses their evidence into one score.

These requirements are necessary rather than sufficient. Retargeting and correspondence techniques~\cite{yan2023imitationnet, dietzel2024assessing} provide building blocks, but organizing them into a scoring function for execution quality remains open. ReCASE answers each challenge as a trainable component as detailed in Sections~\ref{sec:framework} to ~\ref{sec:3.7}.

\subsection{Framework overview}
\label{sec:framework}
ReCASE is designed around the three challenges introduced in Section 3.2. For episode $e$ and camera view $v$, let $X_e^{(v)}$ and $R_e^{(v)}$ denote the robot execution video and the corresponding human reference video, respectively. Given the task description $\ell$, ReCASE predicts a view-level quality score
\begin{equation}
	q_e^{(v)} = f_\Theta\big(X_e^{(v)}, R_e^{(v)}, \ell\big),
	\label{eq:viewscore}
\end{equation}
which is aggregated into the episode-level score $q_e$ as described
in Section ~\ref{sec:3.7}. Figure~\ref{fig:framework} presents the overall
framework, in which modules 1 to 3 answer Challenges 1 to 3 and module 4 performs the aggregation.

\subsection{Interaction-Aware Visual Feature Extraction}
\label{sec:3.4}

\paragraph{Network architecture.}
Following the global-regional encoding design of AE2~\cite{xue2023ae2}, we employ a shared visual encoder $\Phi$ to capture hand--object interactions and global scene context. Originally developed for self-supervised view-invariant representation learning, the encoder here serves the quality scoring objective of Section ~\ref{sec:3.7} under operator supervision, since physical contact relationships and object state changes provide informative cues for fine-grained action understanding~\cite{xue2023ae2, shan2020hands}.

For each video, two bounding boxes localize the hand or gripper and
the manipulated object. Human boxes come from an off-the-shelf
detector~\cite{shan2020hands}, and robot boxes come from the RoboInter-Data annotations~\cite{li2026robointer}, which cover the platforms in our benchmark. Other platforms require annotated or detected gripper boxes, which we leave to future work.

A shared ResNet-50 extracts global features, and RoIAlign extracts
the regional features from each box,
\begin{equation}
	\mathbf{z}_{a,i,k}^{\mathrm{loc}}
	=
	P_{\mathrm{loc}}\left(
	\operatorname{Flatten}\left(
	\operatorname{RoIAlign}
	(\mathbf{A}_{a,i},\mathbf{b}_{a,i,k})
	\right)\right),
\end{equation}
where $a\in\{X,R\}$ denotes the video stream and $k$ indexes the hand/gripper and object regions. A Transformer encoder fuses the global and regional tokens, producing the feature sequences:
\begin{equation}
	\begin{aligned}
		\mathbf{Z}_{X,e}^{(v)}
		&\in\mathbb{R}^{T_x\times d_v},\\
		\mathbf{Z}_{R,e}^{(v)}
		&\in\mathbb{R}^{T_r\times d_v}.
	\end{aligned}
\end{equation}

\paragraph{Challenge-specific validation.}

\begin{figure}
	\centering
	\includegraphics[width=1\linewidth]{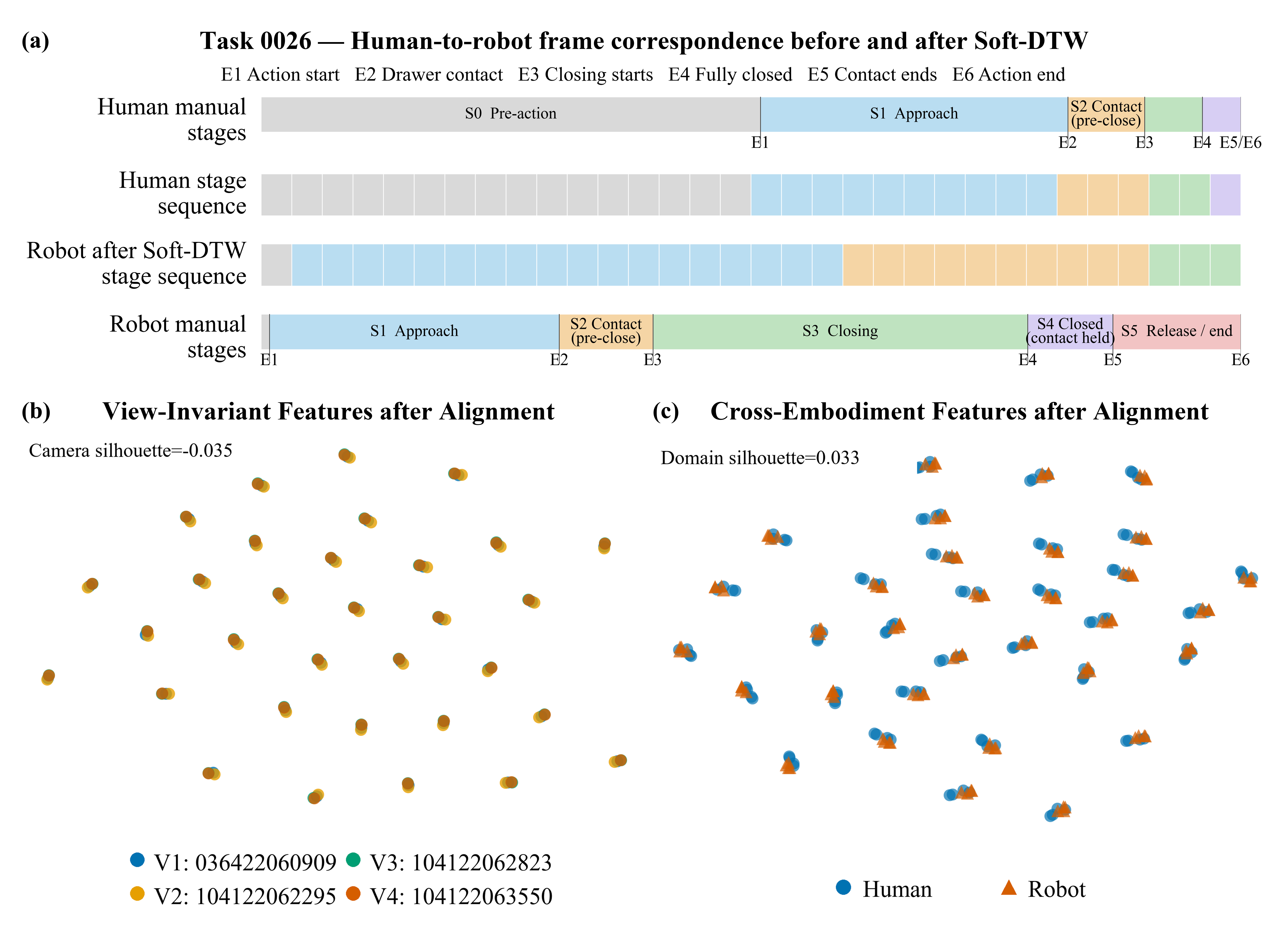}
	\caption{Joint Visualization of Temporal Alignment, View Invariance, and Human–Robot Semantic Consistency on Task 0026}
	\label{fig:validation}
\end{figure}

As shown in Figure~\ref{fig:validation} (b), features from the four camera views are highly overlapped rather than forming camera-specific clusters. The near-zero camera silhouette score ($-0.035$) further indicates that the learned representation is largely insensitive to viewpoint variations while preserving the underlying action semantics.

\subsection{Temporal Alignment}

\paragraph{Network architecture.}
Following AE2~\cite{xue2023ae2}, we use differentiable dynamic time warping to resample the robot sequence onto the human reference timeline. Let $s$ and $t$ index human and robot feature steps, and let $C_{st}$ be the resulting cumulative alignment cost.

For each human step $s$, we normalize the negative cumulative costs over robot steps:
\begin{align}
	P_{st}
	&= \frac{\exp(-C_{st})}
	{\sum_{u=1}^{T_x}\exp(-C_{su})},\\
	\widetilde{\mathbf{Z}}_{X,e}^{(v)}
	&= \mathbf{P}_e^{(v)}\mathbf{Z}_{X,e}^{(v)},\\
	\widetilde{\mathbf{Z}}_{R,e}^{(v)}
	&= \mathbf{Z}_{R,e}^{(v)}.
\end{align}
Each aligned robot feature is thus a weighted combination of robot features on the human reference timeline. The terminal cost $C_{\mathrm{DTW},e}^{(v)}=C_{T_r,T_x}^{(v)}$ is used for quality prediction. This terminal cost operationalizes the similarity $S(X, R)$ defined in Eq. (\ref{eq:c2}), so the score is computed under the optimal stage correspondence rather than under a fixed time index. In AE2, temporal alignment serves as a self-supervised pretext task, whereas here the same mechanism directly supplies a quality cue. 

\paragraph{Challenge-specific validation.}
Figure~\ref{fig:validation} (a) compares the SoftDTW correspondence with linear matching by video progress for task 0026 (closing a drawer). Linear matching maps human frame 48 to robot frame 108.2, after closure, whereas the SoftDTW expected position is robot frame 46.7, within the closing stage. Across the 32 human feature steps, the number of same-stage matches increases from 14 to 30, mainly in the stage before closing.

\subsection{Cross-Embodiment Semantic Alignment}
\label{sec:3.6}

\paragraph{Network architecture.}
Following HR-Align~\cite{zhou2025hralign}, we apply a residual bottleneck adapter to the aligned robot features. This design was introduced to adapt human-pretrained features for robot policy learning, whereas we adopt it so that human and robot
features of the same action stage become comparable for scoring. The human features bypass the adapter. We encode the task description $\ell$ with frozen DistilBERT~\cite{DistilBERT} and masked mean pooling, then project the result and add a positional embedding to obtain the task query $\mathbf{q}_{\ell}$.

For each branch $b\in\{H,\mathrm{Rob}\}$, we project the visual features and add temporal positional embeddings to obtain $\mathbf{V}_{b,e}^{(v)}$. Multi-Head cross-Attention (MHA) then conditions the visual sequence on the task query,
\begin{align}
	\mathbf{m}_{b,e}^{(v)}
	&= \operatorname{MHA}\!\left(
	\mathbf{q}_{\ell},
	\mathbf{V}_{b,e}^{(v)},
	\mathbf{V}_{b,e}^{(v)}
	\right),\\
	\mathbf{F}_{b,e}^{(v)}
	&= \operatorname{Proj}_{\mathrm{out}}\!\left(
	\mathcal{T}\!\left(
	\mathbf{V}_{b,e}^{(v)}+\mathbf{m}_{b,e}^{(v)}
	\right)\right)
	\in \mathbb{R}^{T_r\times512}.
\end{align}
where the context $m_{b,e}^{(v)}$ is broadcast across time, $T$ is a
temporal Transformer, and $\mathrm{Proj}_{out}$ is the learned
output projection. The human and robot branches implement $e_h$ and $e_r$, respectively. 

\paragraph{Challenge-specific validation.}

Figure~\ref{fig:validation} (c) compares human and robot features before and after the full semantic module using the same temporally aligned inputs and camera views. After semantic alignment, human and robot features overlap more in the t-SNE plots within the two illustrated tasks.

\subsection{View-level aggregation and training}

\label{sec:3.7}

For each camera view, we construct quality evidence from the robot
execution features, the human-robot semantic discrepancy, and the
temporal alignment cost. We apply temporal average pooling to the robot
feature sequence to obtain the view-level execution representation
$\mathbf{f}_{\mathrm{Rob},e}^{(v)}$. The human--robot discrepancy
$D_{\mathrm{HR},e}^{(v)}$ is defined as the mean cosine distance between
the corresponding aligned human and robot feature steps. The pooled
robot representation, semantic discrepancy, and temporal alignment cost
$C_{\mathrm{DTW},e}^{(v)}$ are then concatenated and mapped to a
view-level quality score:
\begin{align}
	\mathbf{z}_{\mathrm{qual},e}^{(v)}
	&=
	\left[
	\mathbf{f}_{\mathrm{Rob},e}^{(v)};
	D_{\mathrm{HR},e}^{(v)};
	C_{\mathrm{DTW},e}^{(v)}
	\right], \\
	q_e^{(v)}
	&=
	\operatorname{MLP}
	\left(\mathbf{z}_{\mathrm{qual},e}^{(v)}\right).
\end{align}

Because the reliability of visual evidence varies across camera views,
we adaptively aggregate the view-level predictions into an episode-level
quality score. For an episode with $K$ views, let
$\mathbf{\textbf{q}}_e=[q_e^{(1)},\ldots,q_e^{(K)}]^\top$ denote the view-level scores. We compute their median $m_e$ and the corresponding absolute
deviations $d_e^{(v)}=|q_e^{(v)}-m_e|$. A gating network then produces
normalized view weights:
\begin{align}
	\boldsymbol{\beta}_e
	&=
	\operatorname{Softmax}
	\left(
	G_{\mathrm{view}}
	\left([\mathbf{q}_e;\mathbf{d}_e]\right)
	\right), \\
	q_e
	&=
	\sum_{v=1}^{K}
	\beta_e^{(v)}q_e^{(v)}.
\end{align}


ReCASE is trained end to end with quality supervision and auxiliary
objectives for temporal alignment, semantic alignment, and cross-view
consistency. A mini-batch contains $M$ episodes, each with $K$ views and
a quality label $y_e\in[0,9]$.

\paragraph{Quality supervision.}
We supervise both view- and episode-level predictions:
\begin{align}
	\mathcal{L}_{\mathrm{view}}
	&=
	\frac{1}{MK}
	\sum_{e=1}^{M}\sum_{v=1}^{K}
	(q_e^{(v)}-y_e)^2, \\
	\mathcal{L}_{\mathrm{gate}}
	&=
	\sum_{e=1}^{M}(q_e-y_e)^2.
\end{align}

\paragraph{Cross-view consistency.}
The consistency loss uses fixed, non-learned weights. For each episode $e$, let $m_e$ be the median of the view-level scores and define
\begin{equation}
	a_e^{(v)} = \exp\!\left(-\frac{|q_e^{(v)} - m_e|}{\tau_c}\right),
	\qquad
	\omega_e^{(v)} = \frac{a_e^{(v)}}{\sum_{u=1}^{K} a_e^{(u)} + \epsilon},
	\label{eq:omega}
\end{equation}
where $\tau_c > 0$ is a decay temperature and $\epsilon$ is a small positive constant for numerical stability. The weighted mean
$\mu_e = \sum_{v=1}^{K} \omega_e^{(v)} q_e^{(v)}$ defines the
consistency loss
\begin{equation}
	\mathcal{L}_{\mathrm{cons}}
	=
	\sum_{e=1}^{M}\sum_{v=1}^{K}
	\omega_e^{(v)}
	(q_e^{(v)}-\mu_e)^2.
	\label{eq:lcons}
\end{equation}
Unlike the learned gating weights $\beta_e^{(v)}$ of Eq.~(14) that produce the inference-time aggregation of Eq.~(15), $\omega_e^{(v)}$ is a fixed training-time weighting.

\paragraph{Temporal and semantic alignment.}
Let $C_n^{+}$ and $C_n^{-}$ be the alignment costs for the original and
reversed robot sequences of sample $n$. The temporal objective is
\begin{equation}
	\mathcal{L}_{\mathrm{temp}}
	=
	\frac{1}{MK}
	\sum_{n=1}^{MK}
	\left[
	C_n^{+}
	+
	\max\!\left(0,\, C_n^{+} - C_n^{-} + \delta\right)
	\right],
	\label{eq:ltemp}
\end{equation}
which favors the original temporal order by a margin $\delta > 0$.

For semantic alignment, matched human and adapted robot embeddings form
positive pairs, while other samples and unadapted robot embeddings serve
as negatives [22]. The semantic objective is
\begin{equation}
	\begin{aligned}
		\mathcal{L}_{\mathrm{sem}}
		=
		-\frac{1}{2MK}
		\sum_{i}
		\bigg[ &
		\log
		\frac{S(h_i, r_i)}
		{\sum_{j} S(h_i, r_j) + S(h_i, r'_i)}
		\\
		& +
		\log
		\frac{S(r_i, h_i)}
		{\sum_{j} S(r_i, h_j) + S(r_i, h_i)}
		\bigg],
	\end{aligned}
	\label{eq:lsem}
\end{equation}
where $h_i$, $r_i$, and $r'_i$ are the $\ell_2$-normalized human,
adapted robot, and unadapted robot embeddings of sample $i$, the sums
over $i$ and $j$ run over the $MK$ samples of the mini-batch, and
$S(a, b) = \exp(a^{\top} b / \tau_s)$ is a temperature-scaled
similarity with temperature $\tau_s > 0$.

\paragraph{Overall objective.}
The complete objective is
\begin{equation}
	\begin{aligned}
		\mathcal{L}
		={}&
		\mathcal{L}_{\mathrm{view}}
		+0.5\mathcal{L}_{\mathrm{gate}}
		\\
		&+
		\sum_{j\in\{\mathrm{temp},\mathrm{sem},\mathrm{cons}\}}
		\left[
		\exp(-s_j)\lambda_j\mathcal{L}_j
		+\frac{1}{2}s_j
		\right],
	\end{aligned}
\end{equation}
where
$(\lambda_{\mathrm{temp}},\lambda_{\mathrm{sem}},
\lambda_{\mathrm{cons}})=(0.01,1.0,0.1)$ and the log-scale parameters
$s_j$ are learned during training.

\section{Experiments}
\label{sec:experiments}

\subsection{Experimental Setup}
\label{subsec:experimental_setup}

\paragraph{Dataset and evaluation metrics.}
We evaluate ReCASE on a curated RH20T subset~\cite{fang2024rh20t}
comprising 1,100 episodes, 104 tasks, and 6,546 same-view human--robot
video pairs across three robot configurations. We sample episodes within
each configuration to balance the distribution of operator ratings.
All views of an episode share a rating on a 0--9 scale, where 0 denotes
an emergency, 1 denotes task failure, and 2--9 indicate manipulation
quality.

We group all views of each episode into the same fold and partition
the dataset into 20 folds of 55 episodes. Each split uses 16 folds
for training (880 episodes) and four for validation (220 episodes).
We report episode-level PLCC, SRCC, and MAE.

\paragraph{Implementation details.}
We train ReCASE end to end in PyTorch on a single RTX 3090.
Table~\ref{tab:training_config} summarizes the training settings.

\begin{table}[t]
	\centering
	\caption{Training and video sampling settings for ReCASE.}
	\label{tab:training_config}
	\begin{tabular}{@{}ll@{}}
		\hline
		Setting & Value \\
		\hline
		GPU & NVIDIA GeForce RTX 3090 \\
		Optimizer & Adam \\
		Learning rate & $5\times10^{-5}$ \\
		Weight decay & $10^{-5}$ \\
		Episodes per mini-batch & 2 \\
		View pairs per episode & 3 \\
		Input resolution & $168\times168$ pixels \\
		\hline
	\end{tabular}
\end{table}

\subsection{Comparison with Prior Methods}
\label{subsec:prior_comparison}

\paragraph{Baseline adaptation.}
Robometer originally predicts task progress and success, whereas
RoboJev predicts task completion. We adapt both baselines to
operator-assigned quality ratings using LoRA while retaining their
original prediction structures. We map the adapted outputs to the 0–9 scale, averaging the progress and success predictions of Robometer as $q = 9(0.5p + 0.5s)$ and rescaling the completion output of RoboJev as $q = 9p$. For both baselines, the episode score is the arithmetic mean of the scores from up to three predetermined views.

\paragraph{Quantitative results.}
As shown in Table~\ref{tab:rh20t_comparison}, ReCASE improves on
Robometer in PLCC, SRCC, and MAE. Robometer's progress and success
predictions capture how far an execution advances and whether it
completes the task. Executions with similar progress and outcomes
can still differ in how well the task is performed, which may limit
the ability of their equal-weight combination to distinguish quality.

RoboJev achieves the highest mean PLCC, while ReCASE achieves the
highest mean SRCC and nearly the same mean MAE as RoboJev. This
pattern suggests that RoboJev's score differences more closely follow
a linear relationship with operator ratings, while ReCASE better
preserves the ordering of executions by quality. The PLCC gap of $0.02$ lies within the split-to-split variation of ReCASE ($\pm 0.0557$), so this ordering is not stable across splits, whereas the SRCC gap of $0.09$ exceeds the combined variation of both methods. Taken together, the two methods agree with operator ratings to a comparable degree, and the practical difference lies in deployment. RoboJev must first be adapted to score quality and still shifts by 0.44 points under speed changes as Table 5 shows, whereas ReCASE trains end to end on a single consumer GPU, stays within 0.06 points, and scores a new task from one recorded reference video.
\begin{table}[!t]
	\centering
	\caption{Episode-level quality prediction on RH20T.
		Results are reported as mean $\pm$ sample standard
		deviation over three validation splits.}
	\label{tab:rh20t_comparison}
	\begin{tabular}{llc}
		\hline
		Method & Metric & Value \\
		\hline
		Robometer & PLCC $\uparrow$ & $0.6218 \pm 0.0224$ \\
		& SRCC $\uparrow$ & $0.6495 \pm 0.0310$ \\
		& MAE $\downarrow$ & $2.1099 \pm 0.1254$ \\
		\hline
		RoboJev & PLCC $\uparrow$ & $\mathbf{0.7115 \pm 0.0088}$ \\
		& SRCC $\uparrow$ & $0.6160 \pm 0.0171$ \\
		& MAE $\downarrow$ & $1.9275 \pm 0.3806$ \\
		\hline
		ReCASE (ours) & PLCC $\uparrow$
		& $0.6890 \pm 0.0557$ \\
		& SRCC $\uparrow$
		& $\mathbf{0.7092 \pm 0.0496}$ \\
		& MAE $\downarrow$
		& $\mathbf{1.9260 \pm 0.3225}$ \\
		\hline
	\end{tabular}
\end{table}

\subsection{Robustness to Video Perturbations}
\label{subsec:video_robustness}

\begin{table}[t]
	\centering
	\caption{Episode-level score changes on 220 RH20T validation
		episodes under robot video perturbations. Score changes are
		reported on the 0--9 scale. Spearman's $\rho$ correlates clean
		scores with signed changes $\Delta$.}
	\label{tab:video_robustness1}
	\small
	\setlength{\tabcolsep}{4pt}
	\begin{tabular}{@{}lccc@{}}
		\hline
		Perturbation & $\rho$ & Mean $\Delta$ & Mean $|\Delta|$ \\
		\hline
		Brightness (60\%)
		& $-0.2198$ & $+0.1939$ & $0.2226$ \\
		Gaussian noise ($\sigma=15$)
		& $-0.5801$ & $-0.2368$ & $0.3632$ \\
		JPEG ($Q=20$)
		& $-0.5203$ & $-0.0769$ & $0.2958$ \\
		\begin{tabular}[c]{@{}l@{}}
			Speed change \\
			(2$\times$ slow first half + catch-up)
		\end{tabular}
		& $0.2714$ & $+0.0224$ & $0.0563$ \\
		\hline
	\end{tabular}
\end{table}

\begin{figure}[t]
	\centering
	\includegraphics[width=\linewidth]{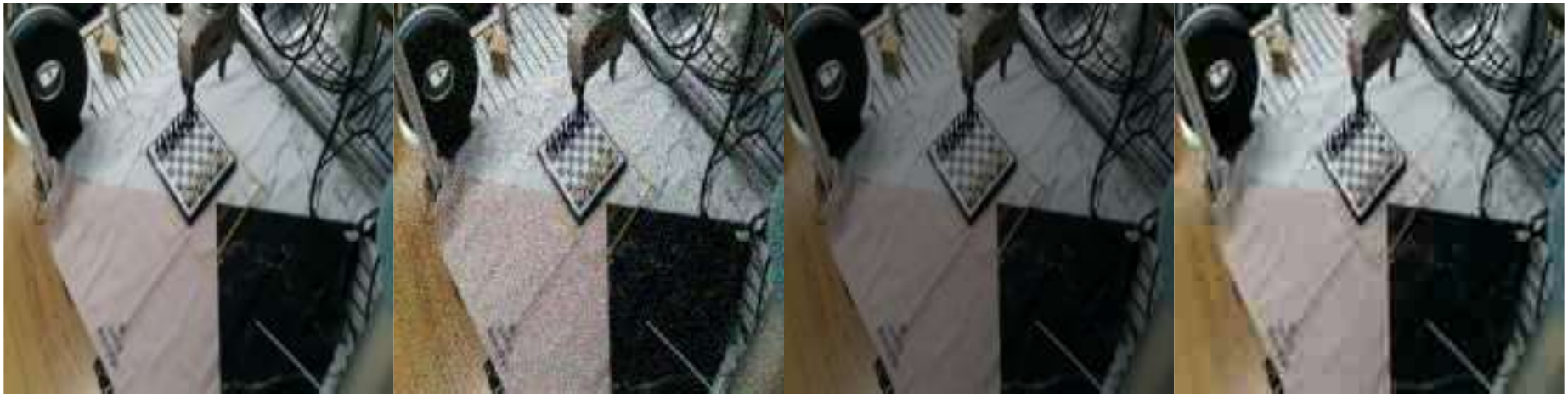}
	\caption{Visualization of the robot-video perturbations evaluated in Table~\ref{tab:video_robustness1}.}
	\label{fig:perturvis}
\end{figure}

Figure~\ref{fig:perturvis} visualizes the frame-level robot-video
perturbations evaluated in Table~\ref{tab:video_robustness1}. From left
to right: the clean frame, brightness reduced to 60\%, additive Gaussian
noise ($\sigma=15$), and JPEG compression ($Q=20$).

On the first RH20T validation split (220 episodes), we reduce brightness to 60\% of its original level, add Gaussian noise  ($\sigma=15$), or apply frame-wise JPEG compression with a quality factor of $Q=20$ to the robot execution videos. The human reference videos remain unchanged.

For each episode, we compute the score change $\Delta_e=q_{e,\mathrm{perturbed}}-q_{e,\mathrm{clean}}$. We report the mean signed change, the mean absolute change, and Spearman's $\rho$ between the clean scores and the signed changes.

As shown in Table~\ref{tab:video_robustness1}, ReCASE scores remain largely stable under reduced illumination, Gaussian noise, and video compression, with mean absolute changes below 0.37 points on the 0--9 scale.

\subsection{Ablation Study}
\label{sec:ablation}

\begin{table}[t]
	\centering
	\small
	\setlength{\tabcolsep}{3pt}
	\renewcommand{\arraystretch}{1.2}
	\caption{Ablation results on the \texttt{run\_02} validation split.
		Parentheses report the relative decrease from the full model,
		$100(m_{\mathrm{full}}-m_{\mathrm{ablated}})/m_{\mathrm{full}}$,
		as a percentage. Bold indicates the best result in each column.}
	\label{tab:ablation}
	\begin{tabular}{@{}lcc@{}}
		\hline
		Model variant & PLCC $\uparrow$ & SRCC $\uparrow$ \\
		\hline
		Full model
		& \textbf{0.7018} & \textbf{0.7040} \\
		\parbox[c]{0.42\columnwidth}{\raggedright
			w/o hand--object\\interaction}
		& 0.6670 ($+4.96\%$) & 0.6808 ($+3.30\%$) \\[2pt]
		\parbox[c]{0.42\columnwidth}{\raggedright
			Fixed frame-to-frame\\alignment}
		& 0.7013 ($+0.07\%$) & 0.7018 ($+0.31\%$) \\[2pt]
		w/o semantic consistency
		& 0.5823 ($+17.03\%$) & 0.6103 ($+13.31\%$) \\
		\hline
	\end{tabular}
\end{table}

We evaluate each component by removing it individually, retraining
the resulting variant on the \texttt{run\_02} training split, and
comparing it with the full model on the same validation split.

Table~\ref{tab:ablation} shows that the full model achieves the highest
PLCC and SRCC on the \texttt{run\_02} validation split. Removing
hand--object interaction leaves only global visual features and reduces
PLCC and SRCC by 4.96\% and 3.30\%, respectively. This suggests that
local features extracted from detected regions help the model
distinguish executions by quality, even when global visual features
are available.

Replacing Soft-DTW with fixed frame-to-frame matching leads to the smallest decreases, with PLCC and SRCC dropping by 0.07\% and 0.31\%, respectively. The two alignment strategies therefore yield similar agreement with operator ratings on this validation split.

Removing semantic consistency produces the largest decreases in both
metrics, lowering PLCC by 17.03\% and SRCC by 13.31\%. Among the
evaluated changes, this ablation has the largest effect on both
linear agreement and rank agreement with operator ratings.

\begin{table}[t]
	\centering
	\caption{Episode-level score changes on 220 RH20T validation
		episodes under the speed-change perturbation
		(2$\times$ slow first half + catch-up). Score changes are
		reported on the 0--9 scale. Spearman's $\rho$ correlates clean
		scores with signed changes $\Delta$.}
	\label{tab:video_robustness2}
	\small
	\setlength{\tabcolsep}{4pt}
	\begin{tabular}{@{}lccc@{}}
		\hline
		Method & $\rho$ & Mean $\Delta$ & Mean $|\Delta|$ \\
		\hline
		Robometer
		& $-0.5241$ & $+0.0010$ & $0.2861$ \\
		RoboJev
		& $-0.2498$ & $-0.0931$ & $0.4434$ \\
		ReCASE (ours)
		& $0.2714$ & $+0.0224$ & $0.0563$ \\
		\hline
	\end{tabular}
\end{table}

To evaluate temporal robustness, we conduct a speed-change perturbation experiment on 220 RH20T validation episodes by slowing down the first half of each video by 2$\times$ and applying a catch-up phase afterward. As shown in Table~\ref{tab:video_robustness2}, ReCASE achieves a mean absolute score change of 0.0563, compared with $0.2861$ for Robometer and $0.4434$ for RoboJev. These results demonstrate that ReCASE provides greater prediction stability under execution speed variations, highlighting the value of temporal correspondence for robust quality assessment.

\section{Conclusion}
\label{sec:conclusion}

We study how to assess execution quality for robot manipulation and propose anchoring evaluation on a reference behavior video instead of a task-specific rubric. This defines cross-embodiment action similarity, where a valid scoring function must be insensitive to viewpoint and appearance, must compare corresponding action stages rather than frame indices, and must place human and robot features in one shared semantic space. We formalize these requirements and prove that invariance to timing makes the score factor through reparametrization orbits. ReCASE realizes these requirements with an interaction-aware visual encoder, a differentiable stage alignment, a language-conditioned semantic alignment, and an adaptive multi-view aggregation. On RH20T, ReCASE agrees with operator ratings on par with dedicated evaluators while remaining stable under visual and temporal perturbations, and it does so with one consumer GPU and no per-task engineering. Future work will study reference-free quality cues and assessment during closed-loop policy execution.

\section*{LLM Usage Statement}
We used ChatGPT, Claude, DeepSeek, and Kimi for language editing, clarity/readability improvements, experimental presentation, and formula checking. The authors reviewed, modified, integrated, and tested all AI-generated code and debugging suggestions to ensure correctness and reliability. Research ideas, methods, experimental configurations, analyses, and conclusions were critically evaluated by the authors, who take full responsibility for the work's accuracy, integrity, and originality.

\bibliographystyle{unsrtnat}
\bibliography{main}

\end{document}